\pdfoutput=1
\documentclass[10pt,twocolumn,letterpaper]{article}

\usepackage[pagenumbers]{cvpr}

\usepackage{tabularx}

\usepackage{enumitem}
\usepackage{tikz}
\usepackage[skins,breakable]{tcolorbox}
\usepackage{makecell}

\newcolumntype{C}{>{\centering\arraybackslash}X}

\usepackage{amsmath,amsfonts,bm}
\usepackage{amssymb}
\def\rvc{{\mathbf{c}}}
\def\gL{{\mathcal{L}}}

\newcommand{\best}[1]{\textbf{#1}}

\newcommand{\datasetlong}{RefRef dataset\xspace}

\makeatletter
\renewcommand\paragraph{%
  \@startsection{paragraph}%
                {4}%
                {\z@}%
                {-1.0ex \@plus -.2ex \@minus -0.2ex}%
                {-1.5ex \@plus -0.2ex}%
                {\normalfont\normalsize\bfseries}}%
\makeatother

\definecolor{cvprblue}{rgb}{0.21,0.49,0.74}
\usepackage[pagebackref,breaklinks,colorlinks,allcolors=cvprblue]{hyperref}

\def\confName{CVPR}
\def\confYear{2027}

\title{Glassmaker: Reconstructing Complex Transparent Objects From Images}

\author{Yue Yin \hspace{3em} Dylan Campbell\\
{\normalsize Australian National University}\\
{\tt\small \{yue.yin1, dylan.campbell\}@anu.edu.au}
}

\makeatletter
\newlength\authorblockextra
\newlength\abstractsaving
\patchcmd\@maketitle{\vspace*{24pt}}{\vspace*{\dimexpr24pt-.5\authorblockextra+.5\abstractsaving\relax}}{}{\PackageError{main}{Could not patch the title block}{}}
\patchcmd\@maketitle{\vspace*{12pt}}{\vspace*{\dimexpr12pt-.5\authorblockextra+.5\abstractsaving\relax}}{}{\PackageError{main}{Could not patch the title block}{}}
\patchcmd\abstract{\vspace*{12pt}\noindent}{\parskip\z@\noindent}{}{\PackageError{main}{Could not patch the abstract}{}}
\patchcmd\endabstract{\vspace*{12pt}}{\vspace{12pt}}{}{\PackageError{main}{Could not patch the abstract}{}}
\AtBeginDocument{%
  \setbox0\hbox{\large\lineskip.5em\begin{tabular}[t]{c}\@author\end{tabular}}%
  \setbox2\hbox{\large\lineskip.5em\begin{tabular}[t]{c}Anonymous \confName~submission\end{tabular}}%
  \global\authorblockextra\dimexpr\ht0+\dp0-\ht2-\dp2\relax
}
\makeatother

\begin{document}
\AddToHookNext{cmd/@maketitle/after}{\begingroup\input{figures/teaser}\endgroup}
\maketitle
\begin{abstract}
Reconstructing transparent objects from posed images is challenging because refraction violates straight-line multi-view consistency.
Even everyday objects, like a glass of white wine, can be complex, due to strong refraction, multiple transparent materials, and tinting.
Here, internal interfaces are difficult to infer from appearance alone, and refracted rays are highly sensitive to small changes in geometry, making local optimization highly dependent on initialization and prone to converge to poor local minima.
To address these challenges, we introduce Glassmaker, an agentic reconstruction method that fits transparent objects using a coarse-to-fine approach.
First, silhouette-based reconstruction initializes the outer surface without relying on photometric consistency, and a vision--language model agent initializes the internal structures and materials, as well as proposing a low-dimensional set of geometry and material parameters.
Second, we globally optimize these parameters to obtain a coarse object fit without getting trapped in local minima.
Last, we locally optimize the mesh vertices with a photometric loss to refine the details.
The method produces an editable 3D asset with explicit geometry and materials.
The agent's interior initialization and object-specific parametrization enable reconstruction of complex transparent objects for which existing local optimization methods fail.
On a large dataset, Glassmaker improves PSNR by 2.26 dB and reduces chamfer distance by a factor of 5.7 compared with the strongest competitor.
\end{abstract}

\section{Introduction}
\label{sec:intro}

Novel view synthesis of transparent objects supports realistic visual experiences in augmented and virtual reality, while recovering their geometry and materials supports robotic manipulation and enables them to be rendered and edited in new scenes.
Both depend on precise modeling of how light interacts with transparent materials.
However, neural radiance field methods~\cite{mildenhall2021nerf,barron2022mip,tensorf,mueller2022instant} and Gaussian splatting approaches~\cite{kerbl3Dgaussians,2dgs,yu2024mipgs} assume that light travels in straight lines and therefore fail on refractive objects.
Specialized methods that model refraction typically rely on controlled capture~\cite{WuZQG018,LyuWLC020,LiLWCW0X23,LiYC20} or assume thin glass~\cite{na2026glint}, a single untinted material~\cite{Deng:tnsr,huang2025transparentgs}, or an infinitely distant background~\cite{nerrf,wang2023nemto}, whereas everyday objects often have more complex structures and materials that remain difficult to reconstruct accurately with existing methods~\cite{refref}.

Two main difficulties make this problem particularly challenging.
First, internal transparent structures are difficult to initialize.
Silhouettes constrain the outer surface but reveal little about concavities, or internal structures~\cite{laurentini1994visual}.
Even when internal structures are visible, their apparent shape and position depend on refraction through surrounding interfaces, making them difficult to model directly from the images.
Second, even a small surface perturbation can substantially shift where a refracted ray lands on the background.
The mapping from surface geometry to background position is nonlinear and can become discontinuous when the ray switches between intersected surfaces; combined with spatial variations in background appearance, this produces a highly non-convex photometric loss.
When a ray lands far from its correct position, local gradients may favor nearby color matches that do not correspond to the correct geometry, trapping gradient-based refinement~\cite{Deng:tnsr} in poor local optima.
Together, these difficulties create a chicken-and-egg problem: recovering geometry requires accurate light paths, while predicting those paths requires a reasonable estimate of the geometry and materials.

To address these challenges, we introduce Glassmaker, an agentic reconstruction method that builds, shapes, and refines transparent objects like a glass artisan.
It uses object-level reasoning to establish a plausible structure, then tests and refines this hypothesis through image-based fitting.
Given posed images, we first construct a visual hull and fit a signed distance field (SDF) to the silhouettes, providing an outer surface initialization without requiring photometric consistency.
A vision--language model agent then supplies what silhouettes cannot reveal, addressing the first difficulty: from the initial outer surface and posed images, it revises the exterior, introduces internal structures, and assigns material properties such as refractive index and absorption.
The second difficulty, the sensitivity of refracted light paths to small surface changes, is handled by a gradient-free coarse global optimization over low-dimensional controls that the agent also defines, such as wall thickness or liquid level.
Unlike local gradient steps, this search explores the entire parameter space, so it can make the large structural changes needed to bring refracted rays near their correct positions.
Finally, starting from this result, where image gradients are reliable, local photometric refinement recovers the surface detail that the low-dimensional controls cannot express.
The output is an editable 3D asset with separate object parts and physical materials, allowing changes to object shape, refractive index, material color, and placement in new scenes.
Our contributions are:
\begin{enumerate}[nosep,leftmargin=*]
    \item an agentic reconstruction method combining object-level reasoning and photometric fitting to recover transparent objects with explicit geometry and physical materials;
    \item an agentic initialization strategy that combines image evidence with structural and material priors to estimate geometry and material properties; and
    \item an agentic dimensionality reduction for coarse symmetry-aware fitting of geometry and materials. %
\end{enumerate}

\section{Related Work}
\label{sec:relwork}

\input{figures/pipeline}

\paragraph{Transparent object reconstruction.}
Reconstructing refractive and reflective materials remains difficult due to the complexity of light paths~\cite{ZhangDCHW00024,LiYC20,msnerf,raydeform,wang2023nemto,GaoZWCZ23,QiuJZYC023,huang2025transparentgs}.
Existing methods can be grouped by their capture assumptions, light-transport models, and handling of internal structure.
Controlled approaches~\cite{WuZQG018,LyuWLC020,LiLWCW0X23,LiYC20} constrain reconstruction using coded background or known illumination, requiring information that is not available in most scenarios.
Among approaches that relax these requirements, several model refraction implicitly using learned refractive-index fields~\cite{BemanaMFS022}, multi-space feature fields~\cite{msnerf}, or offset parameters on the ray path~\cite{raydeform}.
NEMTO~\cite{wang2023nemto} similarly predicts outgoing directions, but assumes an infinitely distant background, limiting its applicability to scenarios with nearby backgrounds.
Another line of approaches model light transport explicitly by tracing rays through surfaces initialized from silhouettes or neural estimates~\cite{yoon2024neural,nerrf,Deng:tnsr,GaoZWCZ23}.
Their photometric fitting depends on this initialization: refracted rays are highly sensitive to small changes in surface geometry, producing a non-convex loss in which wrong background matches can trap optimization in poor local optima.
Silhouette-based initialization also leaves internal interfaces ambiguous, motivating methods that reconstruct opaque interiors within transparent shells~\cite{yang2026opti}.
NU-NeRF~\cite{SunWYG24} extends reconstruction to nested transparent surfaces, but its outside-in fitting makes interior recovery dependent on the estimated exterior.
Gaussian primitives offer an alternative scene representation for tracing reflected and refracted light paths~\cite{loccoz20243dgrt,wu20253dgut}.
TransparentGS~\cite{huang2025transparentgs} adds transparency attributes but assumes two refractions and no internal structure, limiting its treatment of multiple material interfaces.
GLINT~\cite{na2026glint} instead separates interface, reflection, and transmission components, but its negligible-bending assumption restricts its applicability to strongly refractive objects.
These transport restrictions leave everyday objects with strong refraction, multiple interfaces, and color-changing absorption challenging, as demonstrated by RefRef~\cite{refref}.
Glassmaker addresses these difficulties through agentic initialization of complete geometry and physical materials, followed by coarse global optimization of agent-proposed parameters to improve the starting point for local surface refinement.

\paragraph{Agentic 3D reconstruction.}

Vision-language agents increasingly use graphics tools to construct and revise editable 3D scenes, building on work in graphics editing~\cite{huang2024blenderalchemy} and benchmarks of editing and reconstruction capabilities~\cite{gu2025blendergym,liu2026ir3d,liu20263dharnessbench}.
Recent reconstruction methods represent scenes as executable programs, using code edits and visual feedback to recover geometry, materials, and layout from single images~\cite{he2026thinking,li2026lego} or tool-derived evidence from RGB-D scans~\cite{huang2026litereality}.
Other approaches use agent reasoning and rendering feedback to refine generated object assets~\cite{wu2026gator}, or combine shape reasoning with numerical pose optimization to reconstruct and track objects in monocular video~\cite{mazur2026agentstar}.
However, scenes containing transparent objects are more challenging, as internal interfaces are difficult to infer and refraction makes photometric fitting sensitive to initialization.
Our focus is therefore on using visual reasoning to establish the internal structure and material configuration needed for reliable optimization of transparent surfaces.

\section{Agentic Transparent Object Reconstruction}
\label{sec:method}

Given posed RGB images of a scene containing a transparent object, Glassmaker reconstructs an editable 3D asset: explicit meshes for the entire scene, including the background, the object's outer surface, and every internal interface, with a physical material assigned to each part.
An overview is shown in \cref{fig:pipeline}.
From posed images, we first estimate object masks and fit a mesh of the surrounding background with baked lighting.
We use these masks to reconstruct the object's initial outer surface.
Next, a VLM agent uses this surface and the input images to build an object model with internal structures and materials, and proposes low-dimensional parameters for optimization.
We then render this model within the reconstructed scene and fit the proposed parameters through coarse global optimization.
Finally, local refinement with a differentiable ray tracer adjusts the surface geometry to better match the input images.
We describe the method for a single object; a scene with several transparent objects is handled in the same way.

\subsection{Initial Geometry and Scene}
\label{sec:stage-a}

From the foreground object masks, we reconstruct the background with object region masked out and fit the object's outer surface to its silhouettes.

\paragraph{Foreground masks.}
Molmo~2~\cite{clark2026molmo2} recognizes the foreground object and points to it, SAM~3~\cite{sam3segmentconcepts} segments the object from these points, and ViTMatte~\cite{yao2024vitmatte} refines its faint boundary.
Since single-image segmentation can fail, each mask is then checked against the projection of a visual hull built from the other views' masks.
The mask is trimmed and filled where those views agree, and segmented again or discarded if it still disagrees.

\paragraph{Background mesh.}
The background is reconstructed from the image regions outside the foreground object masks.
If the scene is unbounded (i.e., the surroundings are effectively at infinity), we model the background as a panorama parameterized by ray direction.
Otherwise, we reconstruct a mesh of the surroundings with MILo~\cite{guedon2025milo} and bake its vertex colors from the training images.

\paragraph{Silhouette fitting.}
We compute a visual hull~\cite{laurentini1994visual} from the silhouettes and use it to initialize an SDF.
Since the hull carries the error of every individual mask, we then fit the SDF to all masks jointly, which averages these errors out.
We then extract a watertight mesh of the outer surface with marching cubes~\cite{lorensen1998marching}.
At this point, the mesh has no internal structure and ignores concavities that silhouettes cannot reveal, which is what the agent will recover next.

\paragraph{Agentic Initialization.}
A VLM agent converts the outer surface into a complete object with internal structure.
Its input is the silhouette-fitted mesh, the posed images with their masks, and the background mesh.
Its output is a 3D model in which every part of the object is a separate watertight mesh with its own material properties.
The agent also proposes a low-dimensional set of geometry and material parameters for this model, each with an initial value and a range, and a function that maps their values to the vertex positions of the meshes.
These parameters define the search space of the coarse global optimization stage~(\cref{sec:stage-b}).
The agent uses Blender~\cite{blender} via tool calls: it runs
code
to measure and edit geometry, and renders its current model from any training view.
It proceeds in two steps.

\emph{Plan.}
The agent first decides the structure of the object from the images and the outer surface, such as whether it is solid or hollow, which parts it consists of, and what each part is made of, with a refractive index estimated from its prior knowledge of that material.
It then proposes the few parameters that describe the object but that it can only judge roughly, such as a wall thickness, a liquid level, or the radii of a revolved shape, and gives each an initial value, a plausible range, and the input views in which its effect is visible.

\emph{Build.}
The agent builds the object from these values.
Parts with a simple shape are rebuilt from primitives, \eg a vessel as a profile revolved about its axis, while the outer surface mesh is slightly refined to repair any mask artifacts.
It then writes a function that maps the parameters to a mesh, without changing the mesh's topology.
We accept it only if it reproduces the build at the initial values and produces watertight, non-intersecting meshes at every bound.
The prompts and the tool list are given in the appendix.

\subsection{Coarse Global Optimization}
\label{sec:stage-b}
The agent provides a plausible object structure, but its geometry and materials remain approximate.
Small surface changes can substantially shift the refracted background, making local image gradients unreliable at this stage.
We therefore fit the low-dimensional parameters proposed by the agent with gradient-free global optimization.
Throughout this section, fitting losses are evaluated only on pixels inside the foreground object masks.

\paragraph{Staged parameter search strategy.}
In the initial stage, the agent defines geometry and material parameters $\boldsymbol{\theta}$ with initial values and bounds $\mathbf{l} \le \boldsymbol{\theta} \le \mathbf{u}$.
Geometry parameters control quantities such as wall thickness and liquid level through the agent's mesh program; material parameters specify refractive indices and absorption.
Joint fitting is ambiguous because each pixel depends on all interfaces along its light paths, allowing errors in one interface to be absorbed by another.
The agent therefore groups the parameters into ordered stages $\boldsymbol{\theta}^{(1)}, \dots, \boldsymbol{\theta}^{(K)}$, starting with paths that cross the fewest unknown interfaces.
For each stage, the agent specifies which parts to observe and which to avoid; we project these parts into each training view to select a subset of pixels inside its foreground mask.
At each stage $k$, we optimize only the parameters assigned to that stage, keeping those from earlier stages at their fitted values and those from later stages at their initial values.
Parameters that move silhouette-constrained surfaces remain fixed throughout the search.
We optimize each stage with the box-constrained BOBYQA optimizer~\cite{powell2009bobyqa} from two starting points: the current parameter values and values at 70\% of the way from each free parameter's lower bound to its upper bound.
We retain the result with the lower loss to reduce sensitivity to initialization.

\input{figures/flow}

\paragraph{Optical-flow correspondence guidance.}
A color mismatch alone does not indicate how far the refracted background has shifted, since similar colors can occur at different background locations, and can trap optimization in a local minimum.
We therefore use optical flow~\cite{kroeger2016fast} to match each input image to a rendering from the same camera and measure the displacement of corresponding pixels~(\cref{fig:flow}).
For each candidate reconstruction, we recompute the flow $\mathbf{f}_{\mathbf{p}}(\boldsymbol{\theta})$, a 2D displacement in pixels that maps input-image pixel $\mathbf{p}$ to the rendered pixel $\mathbf{p}+\mathbf{f}_{\mathbf{p}}(\boldsymbol{\theta})$ showing the same content.
Let $\Omega_k$ contain the input-image pixels selected by the agent's choices for stage $k$, restricted to the foreground mask.
We minimize their mean flow distance:
\begin{equation}
    \gL_{\mathrm{flow}}(\boldsymbol{\theta}) = \frac{1}{|\Omega_k|} \sum_{\mathbf{p} \in \Omega_k}
    \begin{cases}
        \|\mathbf{f}_{\mathbf{p}}(\boldsymbol{\theta})\|_2, & \text{reliable match},\\
        \tau, & \text{otherwise},
    \end{cases}
    \label{eq:bg-correspondence}
\end{equation}
where $\tau$ is the maximum allowed flow magnitude and the fixed penalty for unreliable matches.
A match is reliable only if it passes the forward--backward consistency check and its flow magnitude is below $\tau$; all other input-image pixels receive the penalty $\tau$.
This penalty prevents failed matches from lowering the loss simply by being excluded.
Reliability checks and distance scaling are detailed in the appendix.
We also measure the photometric error over the same input-image pixels:
\begin{equation}
    \gL_{\mathrm{rgb}}(\boldsymbol{\theta}; \Omega_k) = \frac{1}{3|\Omega_k|} \sum_{\mathbf{p} \in \Omega_k} \big\|\hat{\rvc}_{\mathbf{p}}(\boldsymbol{\theta}) - \rvc_{\mathbf{p}}\big\|^2_2,
    \label{eq:photometric}
\end{equation}
where $\hat{\rvc}_{\mathbf{p}}$ and $\rvc_{\mathbf{p}}$ are the rendered and input-image colors.
We combine the losses with hyperparameter $\lambda$ as
\begin{equation}
    \gL(\boldsymbol{\theta}) = \gL_{\mathrm{rgb}}(\boldsymbol{\theta}) + \lambda\gL_{\mathrm{flow}}(\boldsymbol{\theta}).
    \label{eq:combined-loss}
\end{equation}

\begin{table}[!t]
\centering
\footnotesize
\setlength{\tabcolsep}{0.2pt}
\caption{Quantitative comparison on the synthetic scenes of the \datasetlong~\cite{refref}.
        Geometry is evaluated using two-way chamfer distance (CD, in Blender coordinate units; for reference, the cylinder is 2 units tall) and distance-map mean absolute error (DMAE).
        Novel view synthesis is evaluated using PSNR, foreground-masked PSNR (mPSNR), SSIM, and LPIPS on held-out test views.
        Zip-NeRF and Splatfacto are general-purpose methods; the remaining methods specialize in refractive or reflective objects.
        Results on real captures are reported in \cref{tab:supp-real}.
        }
\label{tab:results}
\vspace{2pt}
\begin{tabularx}{\columnwidth}{@{}p{0.28\columnwidth}*{6}{>{\centering\arraybackslash}X}@{}}
\toprule
 & \multicolumn{2}{c}{Geometry} & \multicolumn{4}{c}{Novel view synthesis} \\
\cmidrule(lr){2-3}\cmidrule(l){4-7}
Method & CD$\downarrow$ & DMAE$\downarrow$ & PSNR$\uparrow$ & mPSNR$\uparrow$ & SSIM$\uparrow$ & LPIPS$\downarrow$ \\
\midrule
Zip-NeRF~\cite{barron2023zipnerf}          & 0.222 & 1.52 & 21.50 & 16.68 & 0.80 & 0.24 \\
Splatfacto~\cite{nerfstudio}              & 0.171 & 12.31 & 19.39 & 14.81 & 0.76 & 0.33 \\
NU-NeRF~\cite{SunWYG24}                  & 0.072 & 0.66 & 20.24 & 19.72 & 0.72 & 0.31 \\
TNSR~\cite{Deng:tnsr}                     & 0.123 & 1.49 & 18.65 & 11.15 & 0.78 & 0.19 \\
TransparentGS~\cite{huang2025transparentgs} & 0.106 & 0.22 & 15.83 & 11.44 & 0.70 & 0.32 \\
R3F~\cite{refref}                         &0.063 & 0.13 & 22.01 & 17.57 & 0.82 & 0.18 \\
\midrule
Glassmaker (ours)                        & \best{0.011} & \best{0.10} & \best{24.27} & \best{19.75} & \best{0.85} & \best{0.12} \\
\bottomrule
\end{tabularx}
\end{table}

\paragraph{Material and texture refitting.}
After the staged search, we fix the geometry and refine appearance using the training images.
We refit refractive indices and absorption for transparent materials, then fit uniform colors and texture maps for opaque parts.
Texture fitting combines observations across views while preserving the initial texture in regions without observations.
The staged fit is retained if held-out validation flow distance does not increase, or if its LPIPS distance is no worse after appearance refitting on both the original and fitted geometries.
The transparent-material and opaque-appearance updates are accepted separately only if they do not increase validation LPIPS~\cite{zhang2018unreasonable}; the final result must also perform no worse than the initialization.

\input{figures/qualitative}

\subsection{Local Refinement}
\label{sec:stage-c}

Coarse global optimization only adjusts the few parameters defined by the agent's program, which cannot recover fine surface details.
Therefore, we introduce a local refinement stage that updates individual mesh vertices while keeping materials and triangle connectivity fixed.
Each vertex moves only along its initial surface normal, pooled from its connected faces, bounded by the distance to neighboring surfaces so two walls cannot collide.
Adjacent internal interfaces, such as liquid meeting an inner container wall, move together
and symmetric vertices move together when rotational or mirror symmetry is detected.
At each iteration, we render all training views, compute the foreground color loss defined in~\cref{eq:photometric}, and smooth the vertex update across neighbors~\cite{nicolet2021large} to discourage bumpy surfaces.
We weight smoothing by edge angles~\cite{fleishman2003bilateral} and the agent proposed per-part smoothness to preserve sharp creases.

We run this vertex refinement from coarse to full image resolution.
However, refracted rays depend directly on surface normals through Snell's law, whereas moving vertices change the normals only indirectly.%
We therefore run a surface normal pass at full resolution: in each iteration, we first hold the vertices fixed and tilt the shading normals directly using the image gradients, then move the vertices so the triangle faces match those tilted normals~\cite{nehab2005efficiently}, and finally reset the shading normal offsets so the normals come purely from the mesh geometry again.
Following this pass, we run a final full-resolution vertex pass to produce the output mesh.

\subsection{Differentiable Ray Tracing}
\label{sec:renderer}

For both optimization stages, we use a differentiable mesh ray tracer, which we describe here.
As in Lyu~\etal~\cite{LyuWLC020}, we first identify the triangles intersected by each ray, then recompute the intersections differentiably to propagate gradients via Snell's law~\cite{born2013principles} to the mesh vertices.
Our implementation additionally supports multiple interfaces and nested materials, reflected and refracted branches weighted by the Fresnel equations~\cite{hecht2012optics}, total internal reflection, and Beer--Lambert absorption~\cite{beer1852bestimmung}.
For each traced path, we compute how moving the mesh vertices changes the ray intersections and directions, assuming that the ray continues to hit the same triangles.
The gradients therefore exclude changes caused by hitting a different triangle or missing the object. %
When a ray leaves the object, we obtain its color from the fixed background representation and add its weighted contribution to the corresponding image pixel.
We estimate background color gradients using finite differences, comparing the sampled background colors under small changes to the ray's exit position and outgoing direction.

\section{Experiments}
\label{sec:experiments}
We evaluate Glassmaker's geometry reconstruction and novel view synthesis on synthetic and real scenes, and examine the contribution of each stage through ablations.

\subsection{Experimental Setup}
\label{sec:setup}
\paragraph{Datasets.}
We evaluate on the RefRef~\cite{refref} dataset, comprising 150 synthetic and 60 real scenes with posed
images.
Its 50 synthetic objects include convex, non-convex, and multi-material shapes, each rendered with textured cube, textured sphere, and varied environment-map backgrounds; real captures include two indoor and two outdoor backgrounds.
Synthetic scenes provide ground-truth geometry and material properties.
Each synthetic scene is split into training (used for per-scene fitting), validation, and test sets of 100 views each.
Real scenes contain 90 training, 10 validation, and 100 test views.

\paragraph{Compared methods.}
We compare against general-purpose novel view synthesis methods Zip-NeRF~\cite{barron2023zipnerf} and Splatfacto~\cite{nerfstudio}, and specialized methods designed for refractive or reflective objects: NU-NeRF~\cite{SunWYG24}, TNSR~\cite{Deng:tnsr}, TransparentGS~\cite{huang2025transparentgs}, and R3F~\cite{refref}.
We assess geometry and novel view synthesis on synthetic scenes, and novel view synthesis on real captures.

\paragraph{Evaluation metrics.}
Following RefRef~\cite{refref}, we evaluate novel view synthesis on held-out test views using PSNR, foreground-masked PSNR, SSIM, and LPIPS.
PSNR measures pixel-level accuracy, while foreground-masked PSNR isolates the object to prevent the background from dominating the score; SSIM and LPIPS assess structural and perceptual similarity.
For synthetic scenes, we measure geometry using chamfer distance between reconstructed and ground-truth surfaces and distance mean absolute error (DMAE) between rendered and ground-truth distance maps.
These geometry metrics distinguish accurate surface recovery from matching image appearance alone.

\paragraph{Implementation details.}
Agentic initialization runs in Blender~5.0~\cite{blender} using Claude Fable~5.2 (Anthropic) with extra-high reasoning effort, starting from a silhouette SDF refined for $2{,}500$ Adam~\cite{kingma2014adam} steps.
Coarse global optimization uses Py-BOBYQA~\cite{powell2009bobyqa} from two starts (initial values and $0.7$ of each range) at $1/4$ resolution ($200\times 200$) for $4$ rounds of $25$ evaluations, with full-resolution DIS optical flow~\cite{kroeger2016fast} ($\tau=30$~px penalty).
Local refinement remeshes to $0.8$~mm edges and optimizes full batches of all training views across five coarse-to-fine steps: vertex updates at $1/16$, $1/8$, and $1/4$ scales ($9$, $12$, and $12$ iterations; $0.05$~mm step), $1/2$ scale ($18$ iterations; $0.05$~mm step), full resolution ($12$ iterations; $0.0125$~mm step), normal optimization with vertex integration ($12$ iterations; $0.3^\circ$ step), and final full-resolution vertex refinement ($12$ iterations; $0.0125$~mm step).
On a single NVIDIA L40S GPU, a scene takes roughly $45$--$60$~min for Stage~A, $30$--$60$~min for Stage~B, and $60$--$90$~min for Stage~C.
We limit differentiation to four surface interactions while continuing forward tracing for longer paths, and exclude pixels flagged as numerically unstable from gradient computation.
The remaining hyperparameters are provided in the appendix.

\subsection{Results}
\label{sec:results}

\paragraph{Geometry and material recovery.}
\label{sec:results-shape}
As shown in \cref{tab:results} and the geometry rows of \cref{fig:qualitative}, Glassmaker achieves the lowest chamfer distance and distance-map error on the synthetic benchmark, reducing chamfer distance by more than fivefold over the strongest competitor, R3F~\cite{refref}.
General-purpose methods such as Zip-NeRF and Splatfacto ignore refraction and compensate for the appearance errors by distorting geometry, producing hollow or fragmented reconstructions.
Specialized surface methods such as TNSR~\cite{Deng:tnsr} and TransparentGS~\cite{huang2025transparentgs} assume a single outer shell with two refractions, which fails on hollow containers and multi-material objects, whereas NU-NeRF~\cite{SunWYG24} often produces noisy or incomplete meshes due to error propagation.
By combining agentic initialization with global and local optimization, Glassmaker recovers outer contours, thin walls, liquid interfaces, and material properties.

\paragraph{Novel view synthesis.}
\label{sec:results-nvs}
Quantitative comparisons in \cref{tab:results} show that Glassmaker outperforms all compared methods across PSNR, foreground-masked PSNR, SSIM, and LPIPS on held-out test views.
The zoom-in crops in \cref{fig:qualitative} show that Glassmaker closely matches the ground truth in nearly every detail, even with complex, high-frequency background patterns viewed through the objects.
It preserves fine refracted structures and reproduces the color tints introduced by the materials.
Other methods struggle to recover these details: some produce slightly miswarped patterns, others blur the background severely, and some fail to reproduce the material tints.
Results on real captures are provided in \cref{tab:supp-real,fig:supp-real}.

\begin{table}[!t]
\centering
\footnotesize
\setlength{\tabcolsep}{0.5pt}
\caption{Ablation study on a subset of the synthetic scenes: two to three representative scenes selected from each object category.
Agent's init. denotes the agent's reconstruction given the initial mesh from visual-hull and SDF fitting, without subsequent global optimization or local refinement; the other ablations remove one component of Glassmaker.
CD denotes two-way Chamfer distance in mesh coordinate units, DMAE denotes distance MAE, and mPSNR denotes masked PSNR.
}
\label{tab:ablation}
\vspace{2pt}
\begin{tabularx}{\columnwidth}{@{}p{0.23\columnwidth}*{6}{>{\centering\arraybackslash}X}@{}}
\toprule
 & \multicolumn{2}{c}{Geometry} & \multicolumn{4}{c}{Novel view synthesis} \\
\cmidrule(lr){2-3}\cmidrule(l){4-7}
Variant & \mbox{CD$\downarrow$} & \mbox{DMAE$\downarrow$} & \mbox{PSNR$\uparrow$} & \mbox{mPSNR$\!\uparrow$} & \mbox{SSIM$\uparrow$} & \mbox{LPIPS$\downarrow$} \\
\midrule
Agent's init.                       & 0.009 & 0.022 & 21.52 & 16.92 & 0.82 & 0.13 \\
w/o agent init.                     & 0.026 & 0.037 & 17.76 & 12.87 & 0.72 & 0.25 \\
w/o global opt.                     & 0.009 & 0.022 & 22.17 & 17.65 & 0.83 & 0.13 \\
w/o local ref.                      & 0.007 & \textbf{0.021} & 22.88 & 18.44 & 0.83 & 0.13 \\
\midrule
Full pipeline                       & \textbf{0.006} & \textbf{0.021} & \textbf{23.81} & \textbf{19.48} & \textbf{0.84} & \textbf{0.12} \\
\bottomrule
\end{tabularx}
\end{table}

\input{figures/ablation}
\paragraph{Failure cases.}
\label{sec:failures}
Objects with highly uneven, rough surfaces remain difficult to reconstruct.
High-frequency changes in surface normals send neighboring refracted rays in substantially different directions, breaking background patterns into small, irregular features.
Even small errors in the estimated geometry can therefore cause large appearance differences, making it difficult for optical flow to establish reliable correspondences between rendered and observed images.
This weakens the guidance for global optimization, while local refinement may converge to incorrect color matches rather than recover the underlying surface geometry.
As a result, errors remain in both fine surface details and the rendered refracted patterns.
To our knowledge, no existing method reliably reconstructs such surfaces from multi-view images of transparent objects.
Examples of these failures are shown in \cref{fig:supp-failures}.

\paragraph{Ablation study.}
\label{sec:ablation}
We evaluate the contribution of each pipeline stage in \cref{tab:ablation} and \cref{fig:ablation}, where every ablated variant degrades both geometry and rendering quality.
Using agentic initialization alone recovers the overall part structure, but its visually estimated dimensions and material properties remain approximate, leaving refracted background patterns misaligned with the input views.
Without agentic initialization, optimization starts directly from the silhouette-fitted outer hull, which misses concavities and internal interfaces, causing subsequent refinement to distort the outer surface to compensate for unmodeled internal refraction.
Without coarse global optimization, local refinement is applied directly to the agent's approximate build, where large initial ray displacements trap image gradients in nearby false color matches and lead to inaccurate geometry.
Without local refinement, coarse global optimization resolves large structural and material offsets, but the reconstruction remains restricted to low-dimensional parametric shapes and fails to capture fine surface detail and local curvature variations.
Combining all three stages allows per-vertex refinement and surface normal pass to recover fine surface detail from a well-aligned initialization, achieving the best geometry and rendering fidelity.

\input{figures/editing}
\paragraph{Editing and reuse.}
\label{sec:results-edit}
Reconstructing explicit multi-part meshes with physical materials allows the recovered 3D assets to be edited to change refractive indices, modify colors, or render objects in new environments, as shown in \cref{fig:editing}.

\section{Conclusion}
\label{sec:conclusion}

We presented Glassmaker, an agentic reconstruction method that recovers editable 3D geometry and physical materials of complex transparent objects from posed images.
By coupling agentic initialization with coarse global optimization and local differentiable refinement, Glassmaker substantially improves both geometric accuracy and novel view synthesis over existing methods.
Despite these gains, several limitations remain.
First, during local refinement, our differentiable ray tracer does not differentiate discrete events where a ray switches to another triangle or misses the object, leaving surface regions governed by these transitions unable to be updated during the local refinement stage.
Second, the VLM agent can misinterpret ambiguous visual cues during initialization and exhibit variation across runs, producing structural errors that neither global nor local optimization can recover.
Third, highly uneven surfaces with dense high-frequency relief scramble refracted rays and remain challenging for all existing multi-view reconstruction methods.
Future work includes integrating quantitative correspondence feedback into the agent's modeling loop, modeling spatially varying roughness, and relaxing the need for calibrated cameras and static backgrounds.

\section*{LLM Usage Statement}
\paragraph{As part of the method.}
The agent in agentic initialization~(\cref{sec:stage-a}) is Claude Fable~5.2 (Anthropic) with extra-high reasoning effort.
It decides the structure and materials of the object, proposes the parameters and fitting stages, and builds the initial model in Blender through tool calls.
Its prompts and tools are given in the supplementary material.

{
\setlength{\parfillskip}{0pt plus 0.6\columnwidth}
\paragraph{For coding and writing.}
We used Claude Code with Claude Opus 5.5 and Claude Fable 5.2 (Anthropic) as an assistant for coding and writing.
It helped write and debug parts of the research code and helped monitor experiment progress.
It wrote the TikZ code that arranges the images in each figure (none of the images is AI-generated, as each is a dataset image or a render of our results).
It rephrased, polished, and shortened parts of the paper text.
The authors designed the method and experiments, reviewed all code and text, and take full responsibility for the content of the paper.\par}

{
    \small
    \bibliographystyle{ieeenat_fullname}
    \bibliography{main}
}

\clearpage
\appendix
\maketitlesupplementary

\section{Method and Implementation Details}
\label{sec:supp-method}

\paragraph{Background reconstruction.}
Unmasked training pixels are projected into an $8192\times 4096$ equirectangular panorama in linear RGB.
If this panorama reproduces the held-out validation views outside the object masks with a mean PSNR of at least $35$~dB, we treat the scene as having an unbounded, distant background at infinity and use the panorama directly.
Otherwise, we triangulate background points from the known training cameras with COLMAP and reconstruct a dense background mesh using MILo~\cite{guedon2025milo} for $18{,}000$ iterations, computing vertex colors by averaging depth-tested training pixel colors across visible views.

\paragraph{Silhouette fitting.}
We first carve a visual hull on a $1$~mm voxel grid from the training masks (requiring $95\%$ view agreement) and initialize an eight-layer, width-$256$ MLP ($6$-octave positional encoding and skip connection at layer~4) to its signed distance field for $4{,}000$ Adam~\cite{kingma2014adam} steps (learning rate $5\times 10^{-4}$ cosine-annealed to $2\times 10^{-5}$) using an $L_1$ SDF loss and an eikonal regularization term (weight $0.1$).
We then fine-tune the SDF against all training masks for $2{,}500$ Adam steps (learning rate $10^{-4}$ cosine-annealed to $10^{-5}$) with $12{,}288$ rays per step.
Along each ray, we evaluate $96$ coarse and $16$ fine samples to find the minimum SDF value $s_{\min}$, convert it to a foreground occupancy probability $\mathrm{sigmoid}(-s_{\min}/\varepsilon)$ (with temperature $\varepsilon$ annealed exponentially from $2$~mm to $0.1$~mm), and optimize it with binary cross-entropy against the mask label, together with the eikonal loss (weight $0.1$).
We extract the outer surface with marching cubes on a grid spanning $520$ voxels along the longest axis of the bounding box.

\paragraph{Agentic initialization.}
\label{sec:supp-agent-record}
In Stage~A, the VLM agent plans and builds the object model using the posed training images and the silhouette-fitted outer surface mesh.
The prompt template and tool list provided to the agent are given in \cref{sec:supp-prompt}.
Before building, a visual-reasoning pass compares the training images against clay and zebra-stripe renders of the initial mesh to identify rotational or mirror symmetry and any symmetry-breaking parts, fitting the corresponding symmetry axis or plane directly to the symmetric portion of the surface.
Through tool calls to a headless Blender backend, the agent inspects the 3D mesh, evaluates surface curvature with zebra-stripe reflections, and compares clay and physically based glass renders against the training images and silhouette masks.
It first proposes the object's part decomposition, material properties, structural parameters, and ordered fitting stages, and then constructs the multi-part 3D model together with a parameter-to-mesh mapping function and a part-selection function.
Before the constructed model is passed to coarse global optimization, automated checks verify that all transparent meshes are watertight, consistently oriented, properly nested, and assigned valid physical materials, and that the parameter-to-mesh mapping function reproduces the constructed mesh at the initial parameter values and produces valid, non-intersecting geometry across the declared parameter bounds.

\paragraph{Coarse global optimization.}
In Stage~B, parameters are normalized to $[0,1]$ before optimization.
For each candidate parameter vector, we render the scene and compute forward and backward dense DIS optical flow~\cite{kroeger2016fast} at full resolution ($800\times 800$, using the medium preset with finest scale~$0$, patch size~$8$, stride~$2$, $50$ gradient-descent iterations, and $10$ variational-refinement iterations) between the training image and the candidate rendering, dividing the resulting displacement magnitudes by $4$ to convert them to Stage~B fitting-resolution ($200\times 200$) pixels in \cref{eq:bg-correspondence}.
A pixel match is reliable if its fitting-resolution magnitude is below $\tau = 30$~pixels and it passes a forward--backward consistency check.
Specifically, in full-resolution pixels, let $\mathbf{q} = \mathbf{p} + \mathbf{f}^{\mathrm{fw}}_{\mathbf{p}}$ be the matched pixel in the rendered image and $\hat{\mathbf{p}} = \mathbf{q} + \mathbf{f}^{\mathrm{bw}}_{\mathbf{q}}$ be its back-projected position in the training image, for which we require
\begin{equation}
    \|\hat{\mathbf{p}} - \mathbf{p}\|_2 = \|\mathbf{f}^{\mathrm{fw}}_{\mathbf{p}} + \mathbf{f}^{\mathrm{bw}}_{\mathbf{q}}\|_2 < 1.5~\mathrm{px},
\end{equation}
where $\mathbf{f}^{\mathrm{fw}}_{\mathbf{p}}$ and $\mathbf{f}^{\mathrm{bw}}_{\mathbf{q}}$ are the forward and backward flow displacements at $\mathbf{p}$ and $\mathbf{q}$.
Unreliable matches and pixels without valid rendered foreground rays receive the fixed penalty $\tau = 30$~pixels.
We average both losses over the selected training views at each stage.
To balance the terms in \cref{eq:combined-loss} without per-scene tuning, we set $\lambda = \gL_{\mathrm{rgb}}(\boldsymbol{\theta}_0) / \gL_{\mathrm{flow}}(\boldsymbol{\theta}_0)$, the ratio of the losses at the start of that stage.

\paragraph{Local refinement.}
In Stage~C, vertex displacements along the initial surface normal are bounded by $1.5$~mm and by $30\%$ of the ray-cast distance to the nearest neighboring surface to prevent thin walls from colliding.
Across the coarse-to-fine schedule, the Laplacian smoothing weights~\cite{nicolet2021large} are $\{30, 10, 5, 12\}$ at $1/16$, $1/8$, $1/4$, and $1/2$ resolution (with $16\times 16$, $8\times 8$, $8\times 8$, and $4\times 4$ supersampling, respectively).
At full resolution ($4\times 4$ supersampling and momentum $0.8$), we use a smoothing weight of $12$ for the initial and final vertex passes, and $1$ for the shading-normal pass with least-squares vertex integration~\cite{nehab2005efficiently}.
Every $3$ iterations, we evaluate held-out validation views at $1/2$ resolution.
We discard any mesh that intersects itself \mbox{or has flipped faces}.

\pagebreak
\begin{table}[!t]
    \centering
    \footnotesize
    \caption{Geometry reconstruction and novel view synthesis on synthetic \datasetlong scenes with Fable~5.2 or Astra~6.2 as the Stage~A initialization agent.}
    \label{tab:supp-agents}
    \vspace{-3pt}
    \setlength{\tabcolsep}{2pt}
    \begin{tabularx}{\columnwidth}{@{}Xrrrrrr@{}}
        \toprule
        Stage A agent & CD$\downarrow$ & DMAE$\downarrow$ & PSNR$\uparrow$ & mPSNR$\uparrow$ & SSIM$\uparrow$ & LPIPS$\downarrow$ \\
        \midrule
        Fable 5.2 & 0.011 & 0.10 & 24.27 & 19.75 & 0.85 & 0.12 \\
        Astra 6.2 & 0.011 & 0.12 & 23.91 & 19.28 & 0.84 & 0.13 \\
        \bottomrule
    \end{tabularx}
\end{table}

\paragraph{Differentiable ray tracing.}
Following the Blender Cycles settings used to render the RefRef synthetic ground truth~\cite{refref}, forward path tracing caps light paths at $12$ total bounces per ray, with separate limits of $12$ transmission, $4$ glossy, and $4$ diffuse bounces.
Unlike Cycles' stochastic Monte Carlo path sampling, our tracer uses deterministic Fresnel splitting at smooth transparent surfaces so that each ray simultaneously follows both its reflected and refracted branches without branching noise (while using $16$ Monte Carlo samples at rough or diffuse surfaces).
During Stage~C backpropagation, we differentiate only through the first $4$ surface bounces rather than all $12$ to avoid unstable gradients from multi-bounce paths and to keep memory and compute tractable, and we set the background finite-difference step sizes to $1.25\times 10^{-4}$~m for ray exit position and $10^{-3}$~rad for ray direction at full resolution.

\paragraph{Real-world capture adaptations.}
Unlike synthetic scenes, real captures involve uncalibrated camera response curves, clipped 8-bit highlights, and hybrid near-and-far backgrounds.
We ray trace a vertex-colored MILo mesh~\cite{guedon2025milo} as the background, which is less faithful than a NeRF and lowers full-image scores.
To cover open sky and distant regions beyond the nearby MILo mesh, we complement the mesh with a far-field panorama fitted to unmasked training pixels whose rays miss it.
Masking the foreground leaves few observations of the background behind the object, where errors in the MILo mesh can distort the refracted image.
To recover bright light sources such as the sun or indoor lamps clipped in 8-bit photographs, we fit a parametric camera tone curve together with a directional sun lobe and bright-region radiance gains from the training images.
We also remove the synthetic Cycles bounce limits so deep internal reflections in thick glass are not terminated to black.
Otherwise, real captures follow the same reconstruction stages as synthetic scenes.

\section{Additional Experimental Results}
\label{sec:supp-results}

\newcommand{\suppgridblocks}{0,1,2,3}
\makeatletter
\newcommand{\settablecaption}{\def\@captype{table}}
\newcommand{\setfigurecaption}{\def\@captype{figure}}
\makeatother
\newcommand{\suppfiguregrid}[3][synthetic]{%
    \def\capturetype{#1}%
    \def\realcapture{real}%
    \def\mixedcaptures{mixed}%
    \def\syntheticcapture{synthetic}%
    \def\blockspacing{0.298}%
    \ifx\capturetype\syntheticcapture
        \def\blockspacing{0.303}%
    \fi
    \def\geometryrow{geom}%
    \def\tgsmethod{tgs}%
    \def\referencecolumn{gt}%
    \def\syntheticrows{zoom/Zoom-in/0.064/0.062,view/NVS/0.162/0.096,geom/Geometry/0.260/0.096}%

    \begin{tikzpicture}[x=\textwidth,y=\textwidth,
        tile/.style={inner sep=0,anchor=south west},
        head/.style={font=\scriptsize,anchor=base,inner sep=0pt},
        rowlabel/.style={font=\scriptsize,rotate=90,inner sep=0pt}]
        \foreach \block in \suppgridblocks{
            \def\sceneprefix{#2}%
            \def\firstscene{1}%
            \let\figurerows\syntheticrows
            \pgfmathsetmacro{\topedge}{-\block*\blockspacing}
            \ifx\capturetype\mixedcaptures
                \ifnum\block>1\relax
                    \let\capturetype\realcapture
                    \def\sceneprefix{failurereal}%
                    \def\firstscene{-3}%
                \fi
            \fi
            \foreach \s in {0,1}{
                \pgfmathtruncatemacro{\scenenumber}{2*\block+\s+\firstscene}
                \edef\scene{\sceneprefix\scenenumber}%
                \pgfmathsetmacro{\leftedge}{0.016+\s*0.492}
                \foreach \method/\methodname [count=\i from 0] in {#3}{
                    \pgfmathsetmacro{\x}{\leftedge+\i*0.098}
                    \node[head] at (\x+0.048,\topedge+0.013) {\methodname};
                    \foreach \kind/\kindname/\offset/\tileheight in \figurerows {
                        \pgfmathsetmacro{\y}{\topedge-\offset}
                        \ifnum\s=0\relax
                            \ifnum\i=0\relax
                                \node[rowlabel] at (0.006,\y+\tileheight/2) {\kindname};
                            \fi
                        \fi
                        \def\showtile{1}%
                        \ifx\capturetype\realcapture
                            \ifx\kind\geometryrow
                                \ifx\method\referencecolumn
                                    \def\showtile{0}%
                                    \draw[black!55,line width=.6pt] (\x,\y+\tileheight) -- (\x+0.096,\y);
                                \fi
                                \ifx\method\tgsmethod
                                    \def\showtile{0}%
                                    \node at (\x+0.048,\y+0.048) {\textemdash};
                                \fi
                            \fi
                        \fi
                        \ifnum\showtile=1\relax
                            \node[tile] at (\x,\y) {\includegraphics[width=0.096\textwidth,height=\tileheight\textwidth]{figures/supplementary/\scene_\kind_\method.jpg}};
                        \fi
                    }
                }
            }
        }
    \end{tikzpicture}%
}

\paragraph{Real captures.}
\Cref{tab:supp-real} compares novel view synthesis on the real scene subset in the \datasetlong~\cite{refref}, averaged over 100 held-out views per scene.
Glassmaker achieves the best SSIM, LPIPS, ZNCC, cropped LPIPS, and VIF.
PSNR is less reliable on these captures, which were recorded with a DJI Osmo Pocket~4 in video mode, using automatic exposure and local tone mapping.
Existing methods learn view-dependent color that absorbs these effects and averages appearance to reduce pixel error, whereas Glassmaker renders physically based light transport with a single global tone curve, which cannot follow frame-dependent exposure or local tone mapping.
Such averaging also blurs fine detail within the object, which PSNR can favor when a sharp refracted edge is slightly misplaced.
To focus on the object region, we also report metrics within the object mask or its bounding-box crop.
Cropped LPIPS~\cite{zhang2018unreasonable}, VIF~\cite{sheikh2006image}, and sharpness (relative gradient magnitude) penalize blur, and full-image ZNCC~\cite{lewis1995fast} ignores global brightness and contrast.
The geometry in \cref{fig:supp-real} shows the cost of fitting pixels at the expense of physics.
Zip-NeRF~\cite{barron2023zipnerf} never recovers the surfaces that refract the light, and its geometry recovered by its density field is only a noisy cloud with floating fragments, almost empty for the perfume bottle.
Glassmaker instead recovers watertight meshes with internal interfaces, such as the water level and the straw, and editable physical materials, far more faithful than any other method.

\begin{figure*}[p]
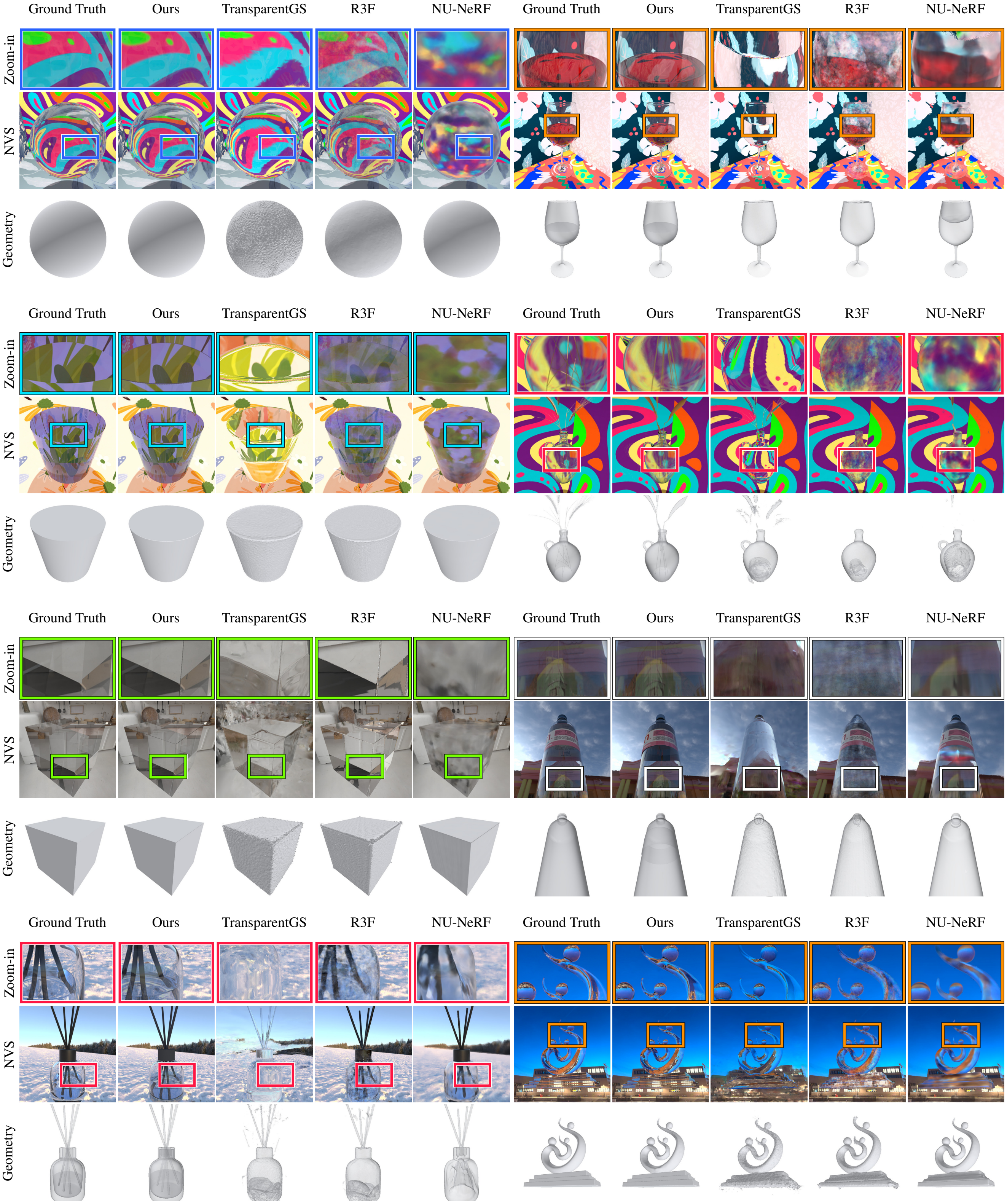

    \centering
    \suppfiguregrid{synthetic}
        {gt/Ground Truth,ours/Ours,tgs/TransparentGS,r3f/R3F,nunerf/NU-NeRF}
    \caption{Additional synthetic comparisons in cube rooms (top row), sphere rooms (second row), and unbounded environment maps (bottom two rows).
    Geometry is rendered from the corresponding camera viewpoint.}
    \label{fig:supp-qualitative}
\end{figure*}

\begin{figure*}[p]
    \centering
    \begin{tikzpicture}[x=\textwidth,y=\textwidth,inner sep=0pt]
        \foreach \prefix [count=\n from 0] in {synthetic1,synthetic2,synthetic3,synthetic8,agent1,agent2,agent3,agent4,agent5,agent6,agent7,agent8,synthetic4,synthetic5,synthetic6,synthetic7}{
            \pgfmathtruncatemacro{\col}{mod(\n,4)}
            \pgfmathtruncatemacro{\row}{floor(\n/4)}
            \pgfmathsetmacro{\leftedge}{0.016 + 0.247*\col}
            \pgfmathsetmacro{\topedge}{-0.287*\row}
            \foreach \method/\methodname [count=\i from 0] in
                {gt/GT,ours/{Ours\\(Fable 5.2)},astra/{Ours\\(Astra 6.2)}}{
                \pgfmathsetmacro{\x}{\leftedge+0.079*\i}
                \node[font=\scriptsize,align=center,anchor=south] at (\x+0.0385,\topedge) {\methodname};
                \foreach \kind/\rowname/\offset/\hh in
                    {zoom/Zoom-in/0.004/0.0497,view/NVS/0.056/0.077,geom/Geometry/0.135/0.077}{
                    \ifnum\col=0\relax
                        \ifnum\i=0\relax
                            \node[rotate=90,font=\scriptsize] at (0.005,\topedge-\offset-\hh/2) {\rowname};
                        \fi
                    \fi
                    \edef\tilefile{figures/supplementary/\prefix_\kind_\method.jpg}
                    \IfFileExists{\tilefile}{
                        \node[anchor=north west] at (\x,\topedge-\offset)
                            {\includegraphics[width=0.077\textwidth,height=\hh\textwidth]{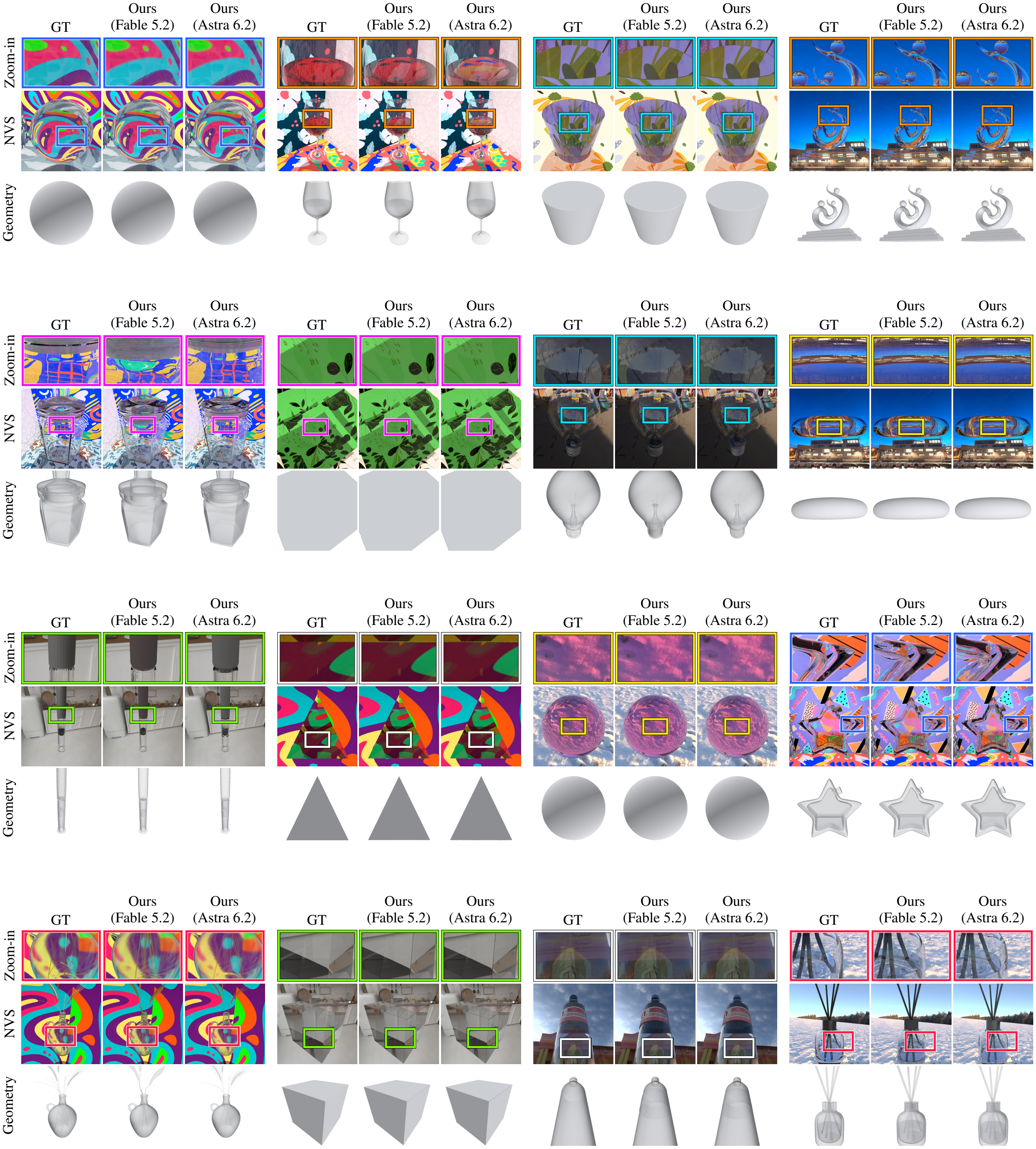}};
                    }{
                        \fill[black!5] (\x,\topedge-\offset) rectangle (\x+0.077,\topedge-\offset-\hh);
                        \node[text=black!50,font=\scriptsize] at (\x+0.0385,\topedge-\offset-\hh/2) {\textemdash};
                    }
                }
            }
        }
    \end{tikzpicture}
    \caption{Glassmaker reconstructions initialized with Fable~5.2 and Astra~6.2 on sixteen synthetic scenes.
    Both agents recover similar geometry and refracted appearance, with minor differences in material tint and fine refracted details.}
    \label{fig:supp-agents}
\end{figure*}

\paragraph{Additional synthetic comparisons.}
\Cref{fig:supp-qualitative} shows additional comparisons on synthetic scenes.
Even when the other methods recover a similar outer shape, Glassmaker matches the ground-truth colors more closely and preserves sharper background details seen through the glass.
\Cref{tab:supp-agents,fig:supp-agents} compare reconstructions initialized with Fable~5.2 and Astra~6.2 in Stage~A.
Both agents produce similar geometry and achieve the same mean Chamfer distance, while Fable~5.2 gives slightly better depth and image metrics, with most visual differences appearing in the color and alignment of refracted details.

\begin{figure*}[p]
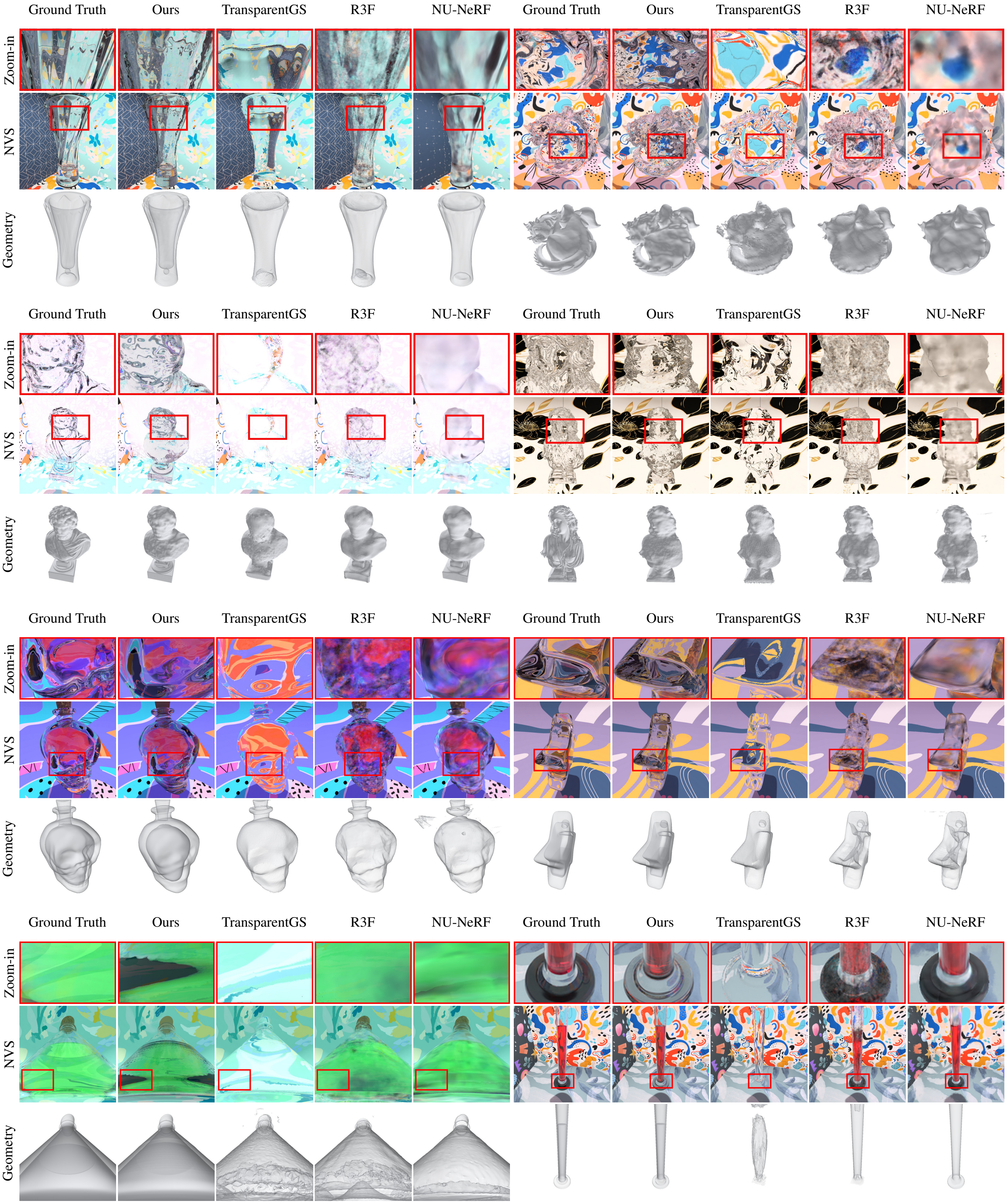

    \centering
    \suppfiguregrid{failure}
        {gt/Ground Truth,ours/Ours,tgs/TransparentGS,r3f/R3F,nunerf/NU-NeRF}
    \caption{Failure cases involving highly uneven surfaces, rapid normal changes, and subtle or ambiguous shape details on synthetic scenes (top half) and real captures (bottom half).
    While our method recovers cleaner overall shapes than other methods, rapid normal variations and ambiguous internal details still lead to missed fine surface details and misaligned refracted patterns.}
    \label{fig:supp-failures}
\end{figure*}

\paragraph{Failure cases and limitations.}
\Cref{fig:supp-failures} shows failure cases on synthetic scenes.
Highly uneven surfaces cause rapid normal changes that scatter neighboring refracted rays in widely different directions, making correspondences unreliable and fine details hard to recover.
In addition, subtle shape details that are hard to see by eye can often be explained by different combinations of geometry and materials, leaving the structure ambiguous.
Even when the overall silhouette is accurate, the reconstruction can introduce or suppress contrast in the refracted image.

\begin{figure*}[p]
    \centering
    \begin{tikzpicture}[x=\textwidth,y=\textwidth,inner sep=0pt]
        \foreach \title [count=\c from 0] in {Reconstruction,New environment,Material edit,IoR edit,Shape edit}{
            \node[font=\small,anchor=base] at ({.025+.192*\c+.091},.012) {\title};
        }
        \foreach \row/\param in {1/{Liquid height $+150\%$},2/{Liquid height $-50\%$},3/{Thickness $+4$\,mm},4/{Liquid height $-52\%$},5/{Liquid height $-40\%$},6/{Liquid height $-50\%$}}{
            \pgfmathsetmacro{\topedge}{-.192*(\row-1)}
            \foreach \kind [count=\c from 0] in {recon,env,color,ior,shape}{
                \node[anchor=north west] at ({.025+.192*\c},\topedge)
                    {\includegraphics[width=.182\textwidth]{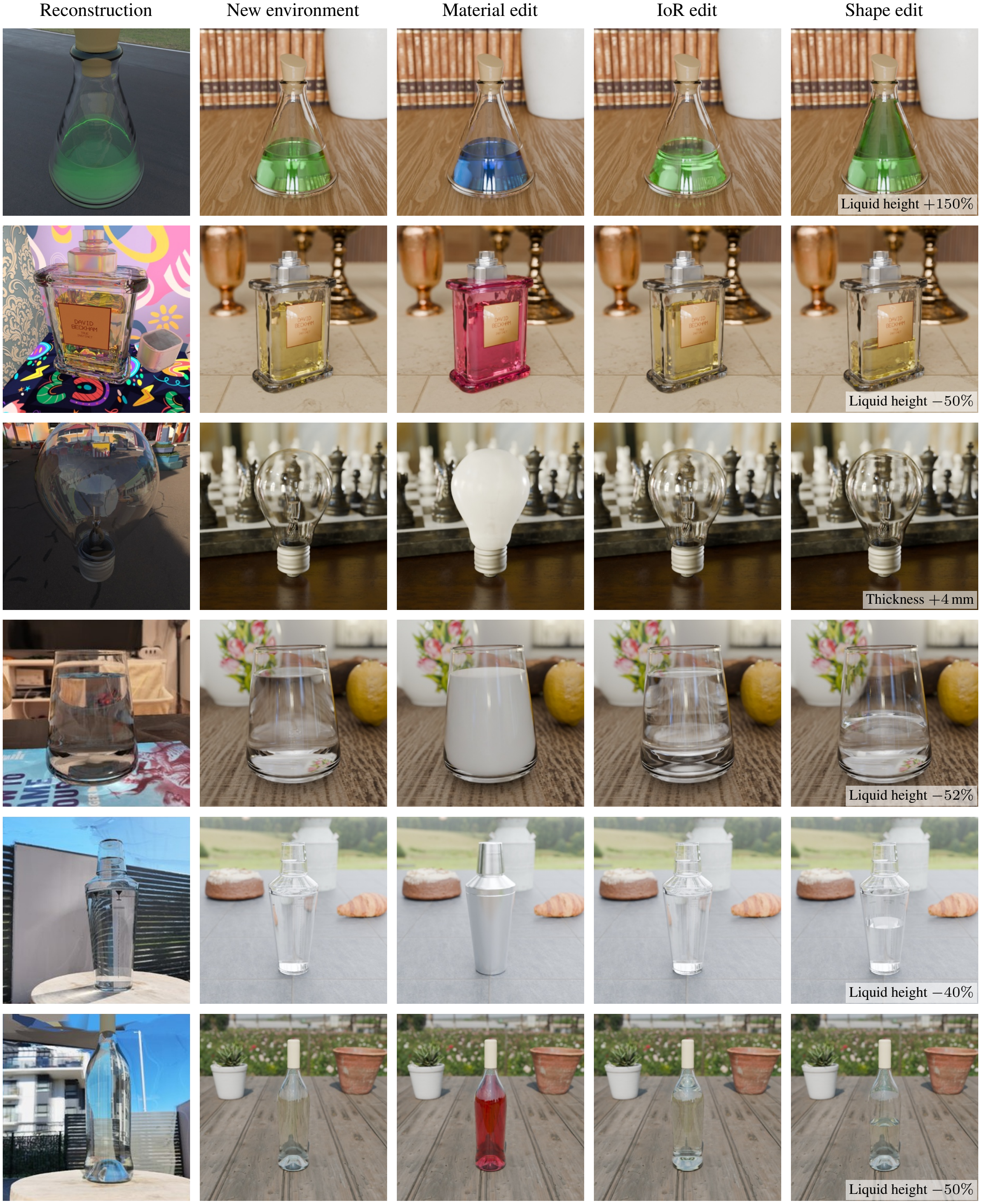}};
            }
            \node[anchor=south east,fill=white,fill opacity=.6,text opacity=1,inner sep=1.5pt,font=\scriptsize]
                at (.975,{\topedge-.182}) {\param};
        }
    \end{tikzpicture}
    \caption{Editing and reuse of reconstructed objects.
    Each reconstruction is placed in a new scene, where all edits are rendered.
    Material edits, from top to bottom, turn the flask's liquid blue, turn the perfume bottle and its contents pink, make the bulb translucent white, replace water with milk, give the shaker a satin metal finish, and change white wine to red.
    The IoR edit sets the edited material to $n=1.85$, and the shape edit changes the liquid level or thickens the glass by the labelled amount.}
    \label{fig:supp-editing}
\end{figure*}

\paragraph{Editing and reuse.}
Unlike radiance fields or single-shell reconstructions that bake refracted appearance into the scene and cannot be modified, Glassmaker recovers separate part meshes, explicit internal interfaces, and physical materials together with low-dimensional shape controls.
This makes the reconstructed objects directly usable as standard 3D assets in downstream graphics applications: as shown across both synthetic and real captures in \cref{fig:supp-editing}, users can place them into new environments with accurate light transport, change the appearance or material type of individual parts, adjust refractive indices, and modify part geometry without re-running optimization.

\clearpage
\begin{figure*}[p]
    \centering
    {\settablecaption
    \footnotesize
    \caption{Novel view synthesis on held-out views of the real capture subset in the RefRef dataset.
    Foreground-region metrics are computed within the ground-truth object mask or its bounding-box crop.
    For Sharp., values closer to 1 are better.}
    \vspace{-6pt}
    \label{tab:supp-real}
    \begin{tabularx}{\textwidth}{@{}l*{8}{C}@{}}
        \toprule
        & \multicolumn{4}{c}{Full image} & \multicolumn{4}{c}{Foreground region} \\
        \cmidrule(lr){2-5} \cmidrule(l){6-9}
        Method & SSIM$\uparrow$ & LPIPS$\downarrow$ & ZNCC$\uparrow$ & PSNR$\uparrow$ & cLPIPS$\downarrow$ & VIF$\uparrow$ & mPSNR$\uparrow$ & Sharp.$\rightarrow$1 \\
        \midrule
        Zip-NeRF & 0.751 & 0.321 & 0.383 & \best{20.64} & 0.459 & 0.509 & \best{17.02} & 0.567 \\
        NU-NeRF & 0.690 & 0.388 & 0.265 & 18.77 & 0.484 & 0.378 & 16.19 & 0.455 \\
        TNSR & 0.575 & 0.584 & 0.159 & 16.16 & 0.697 & 0.165 & 13.09 & \best{1.089} \\
        TransparentGS & 0.575 & 0.397 & 0.115 & 15.99 & 0.535 & 0.219 & 12.28 & 1.090 \\
        R3F & 0.703 & 0.345 & 0.333 & 19.72 & 0.471 & 0.488 & 16.29 & 0.753 \\
        \midrule
        Glassmaker (ours) & \best{0.782} & \best{0.248} & \best{0.458} & 20.27 & \best{0.349} & \best{0.614} & 15.58 & 0.847 \\
        \bottomrule
    \end{tabularx}
    \par}
    \setfigurecaption
    \vspace{12pt}
    \renewcommand{\suppgridblocks}{0,1,2}%
    \suppfiguregrid[real]{real}
        {gt/Ground Truth,ours/Ours,zip/Zip-NeRF,r3f/R3F,nunerf/NU-NeRF}
    \caption{Novel view synthesis on held-out views of real captures.
    Glassmaker recovers cleaner geometry with internal interfaces and preserves sharper refracted background details than the other methods.
    Zip-NeRF geometry is an isosurface of its density field at a voxel opacity of 0.05 (0.02 for the perfume, whose density is lower).}
    \label{fig:supp-real}
\end{figure*}

\onecolumn
\section{Stage A Prompt Template}
\label{sec:supp-prompt}
\begingroup
\newcommand{\promptheading}[1]{%
  \par\addvspace{5pt}\noindent\textbf{#1}\par\nopagebreak[4]}
\newcommand{\promptitem}[2]{%
  \par\hangindent=1.55em\noindent\makebox[1.55em][l]{#1}#2\par}
\newcommand{\pc}[1]{\texttt{#1}}

\tcbset{supp panel/.style={
  enhanced jigsaw,breakable,frame hidden,boxrule=0pt,
  colback=black!4,colbacktitle=black!9,coltitle=black,
  boxsep=0pt,left=10pt,right=10pt,top=7pt,bottom=7pt,
  toptitle=5pt,bottomtitle=5pt,arc=1pt,outer arc=1pt,
  fonttitle=\small\bfseries,fontupper=\footnotesize,
  before upper={\setlength{\parindent}{0pt}\setlength{\parskip}{2.5pt}},
  lines before break=4}}
\hypertarget{stage-a-prompt}{}
\begin{tcolorbox}[supp panel,
  title={Stage A prompt template},
  title after break={Stage A prompt template (continued)}
]
\promptheading{Task}
Reconstruct the \{object\_name\} in Blender from its surface mesh and the photographs, including its inside.
The scene holds \pc{OuterSurface}, a smooth mesh fitted to the \{n\_train\} training masks by a neural signed-distance network.
Treat it as an initial estimate.
It is closed everywhere, knows nothing about the inside, and can miss concavities and fine features that the outlines never see.
Attached are all \{n\_photos\} training photos, in the order \{photo\_ids\}.
Do not look for reference geometry, validation or test images, or earlier fitted results.\par

\promptheading{Repair the outer surface}
The masks are predicted and can miss faint glass edges, so \pc{OuterSurface} may carry holes through thin parts, notches, dents, bumps, and webs of material that join parts lying close together.
Compare clay renders with the photos from several views and repair every such artefact the photos show is not part of the object.
Close a hole through a thin part as one continuous sheet, as thick as its edges show.
Cut a web between two parts only where a photo shows the room through the gap, and keep a part joined to the body wherever no photo shows air between them.
Where a thin part (a handle, a spout, a knob) grows out of the body, rebuild the joint from the two parts' own shapes instead of keeping the filler that the outlines leave in its corners.
Every repair continues the surrounding surface smoothly.
Where the object or a part of it is a simple shape that the photos show clearly (a turned vessel, a flat base, a cylinder, a sphere), you may rebuild it as that shape, for example a jar as a revolved profile, and check with \pc{check\_shape} that it still agrees with the masks.
Leave the rest of \pc{OuterSurface} as it is unless the photos show it is wrong.\par

\promptheading{Plan the structure}
Every object gets this step.
Decide from the photos whether the object is solid, hollow, partly hollow, or has several components, and plan its structure, including glass thickness, cavities, openings, a liquid and its level, the base, and printed or opaque parts.
Do not invent cavities, layers, or parts the photos do not show.
Model each part that can be separated from the main body as its own closed mesh, named after the part, and otherwise use one closed mesh per material, without merging distinct interfaces.
Include every part the photos show, the opaque ones too, since the later fit can adjust a built part but cannot add one.
Name each transparent material after what it is made of, set its IoR to your estimate with \pc{kit.glass\_material(name, ior=...)}, and give it its own colour, judged where that part is seen alone.
Keep the coordinate frame and the overall scale, and keep the whole model below 500,000 triangles.\par

\promptheading{Parameters first, then build}
After this build, a numerical fit (stage B) adjusts the numbers the photos leave uncertain, and a per-vertex refinement (stage C) polishes the surface.
You decide those numbers before you build.\par
\promptitem{1.}{Study \pc{OuterSurface} in 3D with \pc{execute\_blender\_code} (its extents, its radius profile around an axis, and sections through it) together with the photos, and record the model's parameters with \pc{propose\_parameters}.
These are each transparent material's IoR range and absorption, each opaque part's material and colour, and the few independent dimensions the photos leave uncertain, such as a wall or base thickness, a liquid level, a gap between parts, or the radii of a revolved body.
Give each its current value, the range it could lie in, and the photos that show it.}
\promptitem{2.}{Build the model so that each parameter is an actual number of the construction (a profile radius you lathe, the thickness you give a wall, the height you cut a liquid at), and revise the parameters if the build shows one was wrong or missing.}
\promptitem{3.}{Write the fit plan below, check it against the finished model with \pc{check\_fit\_plan} until it passes, and submit the model with \pc{submit\_model}.}

\promptheading{Fit plan}
The plan is one JSON object with the fields \pc{materials}, \pc{opaque}, \pc{structural}, and \pc{notes}.\par
\promptitem{\textbullet}{\pc{materials} has one entry per transparent material, giving whether to fit its IoR and over which range (from the kinds of glass or liquid it might be), its absorption (\pc{none}, \pc{grey}, or \pc{rgb}), its roughness and whether to fit it, and the views and reason behind each choice.}
\promptitem{\textbullet}{\pc{opaque} has one entry per opaque material, giving \pc{diffuse} or \pc{metal}, its colour or texture, a roughness range for metal, and the views that show its colour best.}
\promptitem{\textbullet}{\pc{structural.python\_source} defines \pc{build\_geometry(seed, values)}, a deterministic NumPy function that moves the vertices of the model's meshes (\pc{seed}) for parameter values in mm using the provided \pc{kit} helpers.
It must reproduce the seed exactly at the initial values and keep every mesh closed, consistently oriented, and free of intersections over the declared ranges, and also build values beyond them wherever the geometry stays valid.
The meshes are re-triangulated before fitting, so select vertices by position, never by index.}
\promptitem{\textbullet}{\pc{parameters} lists the uncertain dimensions, usually two to eight independent physical quantities, each with its initial value, a range wide enough to contain the truth (at least half to double a thickness or gap, and at least 2\,mm either way, subject to physical feasibility and non-intersection constraints), the geometry operation, the affected objects, and the evidence.
\pc{observables} are dimensions measured by casting rays through the built meshes, one per parameter, and \pc{expected\_effects} give the change of each observable per millimetre of each parameter, which a verifier checks.}
\promptitem{\textbullet}{\pc{select\_parts(seed)} names the regions the fit uses or avoids (for a vessel, the plain wall band, the rim, prints, the base, the liquid and its surface), and each part has a smoothness value for stage C, from 4 for mirror-smooth surfaces to 0.25 for fine detail such as facets or engraving.}
\promptitem{\textbullet}{\pc{stages} orders the fit so that each stage uses only pixels whose rays cross the parts it changes (\pc{through}) and none of the parts fitted later or built only roughly (\pc{avoid}), from camera elevation bands that see them.
Each stage fits at most four quantities.}

\promptheading{Stage order, simplest light paths first}
\promptitem{1.}{Rays through solid glass parts, which depend only on the outside and the glass, fit that glass's IoR and absorption.}
\promptitem{2.}{Rays crossing only plain walls with the room behind them fit wall thickness.}
\promptitem{3.}{Rays through a liquid between walls already fitted, away from its surface and bottom, fit the clearances between liquid and glass and the liquid's IoR and absorption.}
\promptitem{4.}{Views from above and below fit the base thickness, bottom clearance, underside shape, and liquid level together.}
\promptitem{5.}{Anything left comes last, with the views that show it best.}
A stage can only reach the true values if the builder can make the true shape where its rays go.
A curved base must move all of its layers together, and a wall whose thickness changes with height needs a thickness profile with a few control heights.
Keep every stage's rays out of any region the builder cannot express well.\par

\promptheading{Tools}
\pc{execute\_blender\_code} (Blender Python with \pc{measure} and \pc{kit}), \pc{render\_view} (clay or full glass render beside the photo), \pc{check\_shape} (outline agreement with every training mask), \pc{view\_maps} (estimated normal and depth maps of the photos), \pc{check\_model} (closed meshes, nesting, and materials), \pc{propose\_parameters}, \pc{check\_fit\_plan}, and \pc{submit\_model}.\par

\promptheading{Notes to submit}
State the structure and materials you decided on and the training views that support them, each artefact you repaired and the views that show it, and one row per part with its mesh, material, IoR estimate and its basis, what you kept or changed from \pc{OuterSurface}, and how sure you are.
Name the views you used to judge each transparent part's colour.\par
\par\addvspace{6pt}\noindent\textit{The \{object\_name\} placeholder is filled automatically with the name Molmo~2~\cite{clark2026molmo2} gives the foreground object when it recognizes it for segmentation, and the photo placeholders list the training images.}\par
\end{tcolorbox}
\endgroup

\end{document}